\documentclass{article} 
\usepackage{iclr2027_conference,times}

\usepackage{hyperref}
\usepackage{url}

\usepackage[T1]{fontenc}
\usepackage{amsmath,amssymb,amsthm,booktabs,graphicx}
\usepackage{subcaption}
\usepackage{algorithm,algpseudocode}
\usepackage{tikz}
\usetikzlibrary{arrows.meta,positioning,fit}
\usepackage{multirow}

\let\cite\citep
\hypersetup{colorlinks=true,citecolor=blue,linkcolor=blue,urlcolor=blue}
\newtheorem{proposition}{Proposition}
\newcommand{\concord}{\textsc{ConCord}}

\title{\underline{Con}fidence \underline{C}o\underline{or}dination: Adaptive Decomposition and Execution of Long-Horizon Tasks}

\author{
Ehsan Latif$^{1}$\thanks{Correspondence to: ehsan.latif@cognizant.com} , Hormoz Shahrzad$^{1}$,  Babak Hodjat$^{1}$, Risto Miikkulainen$^{1,2}$, Elliot Meyerson$^{1}$ \\
$^{1}$Cognizant AI Lab, San Francisco, CA, USA \\
$^{2}$The University of Texas at Austin, Austin, TX, USA
}

\iclrfinalcopy 
\begin{document}
\maketitle
\begin{abstract}
Large language models have made substantial progress in reasoning and task execution, but extending their capabilities to long-horizon operations requires careful problem decomposition and error control. Decomposition makes individual subproblems easier to solve but introduces additional coordination and state-transfer costs. Determining an appropriate decomposition therefore remains central to reliable long-horizon execution. This paper proposes the \underline{Con}fidence \underline{C}o\underline{ord}ination (\concord) framework, which addresses the problem through adaptive decomposition and Monte Carlo Tree Search-based execution. The framework explores alternative partial solutions using confidence estimates and dependency checks, allowing subproblems to contain multiple execution steps. The theoretical analysis provides a foundation for solvability and scalability by linking subproblem size and execution reliability to final-answer accuracy and cost over longer task horizons. To validate this theoretical advantage, experiments were conducted to compare {\concord} to state-of-the-art monolithic language models and prior decomposition approaches in a long-horizon challenge domain: matrix multiplication with varying numbers of matrices (horizon) and dimensions (complexity).
{\concord} successfully solved the task at twice the horizon of the best-performing monolithic model with the same budget. 
More generally, the decomposition and execution configuration could be tuned to achieve lower cost and/or higher accuracy than alternative approaches. {\concord} thus provides a way to use given resources to solve more complex long-horizon problems.
\end{abstract}

\par\addvspace{6pt}
\noindent\begin{minipage}{\linewidth}
\centering
\resizebox{\linewidth}{!}{%
\begin{tikzpicture}[x=1cm,y=1cm,font=\sffamily\small,>=Latex,
flow/.style={->,line width=.9pt,draw=black!50},
chosen/.style={->,line width=1.8pt,draw=teal!75!black},
branch/.style={draw=black!25,line width=.85pt},
state/.style={circle,draw=black!35,fill=white,minimum size=5mm,inner sep=0pt},
active/.style={state,draw=teal!75!black,fill=teal!12,line width=1.2pt},
smalllabel/.style={font=\sffamily\scriptsize,text=black!65}]
\useasboundingbox (-.03,.85) rectangle (13.93,6.35);
\fill[blue!3,rounded corners=6pt] (0,1.55) rectangle (3.2,6.3);
\fill[teal!3,rounded corners=6pt] (3.45,1.55) rectangle (9.05,6.3);
\fill[orange!5,rounded corners=6pt] (9.3,1.55) rectangle (13.9,6.3);
\node[font=\sffamily\bfseries] at (1.6,5.92) {Decompose};
\node[font=\sffamily\bfseries] at (6.25,5.92) {Search with MCTS};
\node[font=\sffamily\bfseries] at (11.6,5.92) {Evaluate candidates};
\foreach \x/\lab in {.5/1,1.23/2,1.96/3,2.69/T}{
 \draw[draw=blue!45,fill=white,rounded corners=1pt] (\x-.25,4.64) rectangle (\x+.25,5.14);
 \draw[blue!20] (\x,4.66)--(\x,5.12) (\x-.23,4.89)--(\x+.23,4.89);
 \node[smalllabel] at (\x,4.35) {$A_{\lab}$};
}
\node[fill=blue!3,inner sep=0pt,font=\tiny] at (2.33,4.88) {$\cdots$};
\draw[flow] (1.6,4.02)--(1.6,3.6);
\draw[teal!65!black,fill=teal!10,rounded corners=3pt] (.24,2.95) rectangle (1.44,3.5);
\draw[blue!65,fill=blue!8,rounded corners=3pt] (1.6,2.95) rectangle (2.96,3.5);
\node at (.84,3.22) {$A_1A_2$};
\node at (2.28,3.22) {$A_3\cdots A_T$};
\node[smalllabel] at (1.6,2.55) {Multi-operation blocks};
\node[smalllabel] at (1.6,1.95) {$U(s)$ determines policy};
\draw[flow] (3.03,3.25)--(3.73,3.25);
\node[active] (root) at (6.25,5.05) {$s$};
\node[state] (l) at (4.7,4.02) {};
\node[active] (c) at (6.25,4.02) {};
\node[state] (r) at (7.8,4.02) {};
\draw[branch] (root)--(l) (root)--(r);
\draw[chosen] (root)--(c);
\node[state] (ll) at (4.08,2.98) {};
\node[state] (lr) at (5.03,2.98) {};
\node[active] (cl) at (5.85,2.98) {};
\node[state] (cr) at (6.9,2.98) {};
\draw[branch] (l)--(ll) (l)--(lr) (c)--(cr);
\draw[chosen] (c)--(cl);
\node[draw=orange!80!black,circle,fill=orange!12,minimum size=5mm,inner sep=0pt] (reject) at (8.1,2.98) {$\times$};
\draw[branch,dashed] (r)--(reject);
\node[active] (leaf) at (5.85,2.02) {};
\draw[chosen] (cl)--(leaf);
\node[smalllabel,anchor=west] at (6.23,2.02) {Selected path};
\draw[flow] (r.east)--(9.52,4.02);
\node[smalllabel,fill=white,inner sep=1pt] at (8.86,4.28) {Expand};
\draw[->,draw=teal!65!black,dashed,line width=1pt] (11.65,5.22)--(11.65,5.5)--(6.25,5.5)--(root.north);
\node[smalllabel,fill=teal!3,inner sep=1pt] at (8.1,5.5) {Back up values};
\foreach \x/\len in {10.05/.32,11.55/.64,13.05/.43}{
 \draw[black!20,fill=white,rounded corners=2pt] (\x-.4,4.48) rectangle (\x+.4,5.12);
 \foreach \dx/\dy in {-.16/0,.12/0,-.16/.23,.12/.23}{\fill[blue!40] (\x+\dx,4.68+\dy) circle (1.1pt);}
 \fill[black!10,rounded corners=1pt] (\x-.34,4.58) rectangle (\x+.34,4.64);
 \fill[teal!65!black,rounded corners=1pt] (\x-.34,4.58) rectangle (\x-.34+\len,4.64);
}
\node[draw=blue!50,fill=white,rounded corners=2pt,minimum width=1.65cm,minimum height=.5cm,font=\sffamily\scriptsize] (agreement) at (10.45,3.87) {Agreement $D_i$};
\node[draw=orange!80!black,fill=orange!12,rounded corners=2pt,minimum width=1.65cm,minimum height=.5cm,font=\sffamily\scriptsize] (verifier) at (12.65,3.87) {Verifier $v_i$};
\draw[flow] (11.15,4.43)--(agreement.north);
\draw[flow] (12.02,4.43)--(verifier.north);
\node[smalllabel,fill=orange!5,inner sep=2pt] (scores) at (11.6,3.17) {$U(c)$ \quad $P(c)$};
\draw[flow] (agreement.south)--(scores.north west);
\draw[flow] (verifier.south)--(scores.north east);
\draw[flow] (scores.south)--(11.6,2.8);
\draw[orange!70!black,fill=white] (11.6,2.8)--(12.22,2.36)--(11.6,1.92)--(10.98,2.36)--cycle;
\node[font=\sffamily\tiny,align=center] at (11.6,2.36) {Dependency\\checks};
\draw[flow] (10.98,2.36)--(10.08,2.36);
\node[smalllabel] at (10.22,2.66) {Pass};
\node[smalllabel] at (10.12,2.08) {$U(s)$};
\draw[flow] (12.22,2.36)--(13.15,2.36);
\node[smalllabel] at (13.03,2.66) {Reject};
\node[smalllabel] at (13.12,2.08) {$\times\quad 0$};
\node[font=\sffamily\scriptsize] at (1.6,1.12) {(a) Adaptive decomposition};
\node[font=\sffamily\scriptsize] at (6.25,1.12) {(b) Search over partial solutions};
\node[font=\sffamily\scriptsize] at (11.6,1.12) {(c) Candidate evaluation};
\end{tikzpicture}%
}

\captionsetup{skip=4pt}

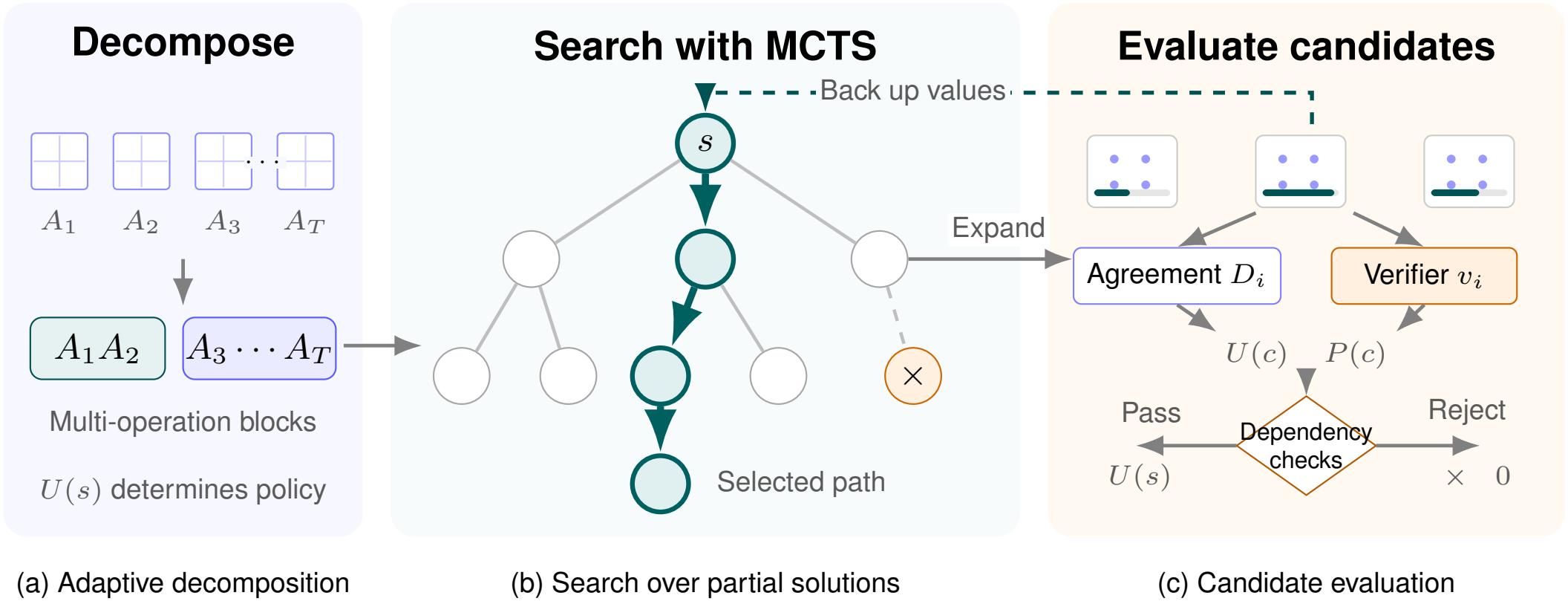
\captionof{figure}{{\concord} overview. \textbf{(a)} The decomposition policy groups operations into subproblems. \textbf{(b)} MCTS explores alternative partial solutions within resource limits. \textbf{(c)} Agreement, verifier scores, and dependency checks guide candidate evaluation. Bars show schematic confidence scores. Together, decomposition and search organize dependent operations to balance reliability and cost.}
\label{fig:overview}
\end{minipage}
\par\addvspace{6pt}

\section{Introduction}
\label{intro}
Recent progress in language-model reasoning has highlighted the importance of the reliable long-horizon execution. 
\citet{shojaee2025thinking} examined the limits of reasoning models and reported accuracy collapse as required number of task steps (e.g., in Towers of Hanoi) increased beyond model-dependent thresholds.
With the goal of isolating the reliability of execution from planning and knowledge management, \citet{sinha2026illusion} found that small absolute error rates in per-turn accuracy led to catastrophic collapse in long-horizon tasks, even with the most capable base models.
To overcome these pitfalls, \citet{meyerson2025maker} proposed MAKER, which solved a Towers of Hanoi task with more than one million steps using focused agents and local error correction through per-step voting. Together, the studies motivate a closer examination of how the organization of model calls affects the length and complexity of tasks a system can complete.

Large problems that cannot be solved atomically require decomposition into subproblems, but the choice of decomposition level requires balancing reliability and cost. Extreme decomposition into smaller subproblems can make each model call easier, but they require more model calls and transfers of intermediate results \cite{meyerson2025maker,liu2025select}. However, the additional model calls and transfers increase coordination cost. Therefore, decomposition must be optimized for both final-answer accuracy and cost \cite{kapoor2024agents,wang2024budget}.
Even with appropriate decomposition, two execution challenges remain.
First, the partial solutions must be verified before merging into the final solution, but additional verification consumes the same limited budget \cite{snell2025scaling,wang2024budget}.
Second, each selected partial solution must also provide compatible inputs and intermediate results for later subproblems. Hence, the challenge is to coordinate decomposition and execution effort while preserving dependencies.

The \underline{Con}fidence \underline{C}o\underline{ord}ination ({\concord}) framework addresses these challenges through adaptive decomposition and confidence-guided Monte Carlo Tree Search (MCTS). The adaptive decomposition module splits subproblems until it chooses direct execution or reaches a resource limit. The MCTS uses confidence estimates to guide exploration among partial solutions to each subproblem within resource limits. Dependency checks assess whether the partial solutions use compatible inputs and intermediate results for reliable subsequent executions.

Figure~\ref{fig:overview} illustrates the interaction between decomposition, search, and evaluation. The decomposition breaks the problem into groups of subproblems, and the controller explores partial solutions under limits on rollouts, search depth, and model calls. Response agreement and verifier scores supply confidence estimates for search, while dependency checks reject structurally incompatible partial solutions. Along a completed path, each accepted block passes its resulting matrix to the next block.

The paper makes the following contributions:
\begin{itemize}
\item A method for organizing dependent long-horizon execution under resource limits: {\concord} integrates variable-size subproblems, confidence-guided MCTS, and dependency checks in a general search controller.
\item A theoretical foundation for solvability and scalability: the analysis derives an accuracy bound and cost model linking subproblem size, execution reliability, and horizon.
\item Empirical validation in a budget-constrained long-horizon challenge domain: {\concord}'s recursive decomposition reached 2x longer horizons than monolithic models and prior decomposition methods.
\end{itemize}


Overall, the results suggest that adaptive decomposition, confidence-guided search, and careful use of verification can be combined to scale long-horizon execution of LLMs in a cost-effective way. 

\section{Background}
\label{sec:background}
Decomposition-based approaches to long-horizon execution must organize subproblems, assess candidate answers, and preserve the information needed by later subproblems. Prior work has addressed these requirements through fine decomposition, adaptive reasoning structures, and local error control.
This section discusses prior work and identifies the remaining gaps that motivate {\concord}.

\subsection{Decomposition and adaptive execution}
MAKER combined maximal decomposition with local error correction \cite{meyerson2025maker}. Each agent executed one predefined step. Repeated sampling of agents was run on each step until an answer reached a specified voting margin.
The system rejected responses with structural warning signs before voting. 
These simple techniques were sufficient to complete a Towers of Hanoi instance with more than one million dependent steps with zero errors.
The main drawback of MAKER is that it requires a prespecified subtask decomposition, which can lead to innefficiencies both in cost and reliability.
{\concord} addresses this limitation through an adaptive decomposition policy that permits multiple operations per subproblem.

Other prior work has investigated adaptive decomposition.
Select-Then-Decompose, the closest related approach, selects a pre-defined strategy based on task characteristics and verifies the resulting answer \cite{liu2025select}. Graph of Thoughts represents intermediate answers and dependencies as a graph, supporting aggregation and refinement \cite{besta2023got}. ARIES uses policy agents to adapt graph transformations during execution \cite{gimenes2025aries}. Pre-defined strategy selection, Select-Then-Decompose, and ARIES's graph adaptation leave adaptive decomposition unresolved for interdependent subproblems where precise subproblem-to-subproblem state transfer is critical.
{\concord} addresses this gap by combining variable-size subproblems with explicit dependency checks and a PUCT-style controller for candidate exploration; whether repeated multi-branch search improves reliability is an empirical question rather than an established result of the present experiments.
{\concord} addresses this gap by combining variable-size subproblems with explicit dependency checks, while using MCTS to boost reliability.

MCTS is a general tool for balancing exploration of candidate continuations against further evaluation of promising branches \cite{kocsis2006uct}.
Reasoning via Planning uses a language model to simulate state transitions within MCTS \cite{hao2023rap}.
Language Agent Tree Search combines MCTS with reflection and environment feedback \cite{zhou2024lats}. Applying such search to dependent execution also requires a policy defining the work assigned to each continuation. However, RAP and LATS do not provide an explicit policy for adapting subproblem size to balance execution reliability and coordination cost. {\concord} complements MCTS with an adaptive decomposition policy defining how much work each subproblem contains. MCTS uses confidence estimates to explore candidate partial solutions within resource limits, while dependency checks reject incompatible partial solutions.


\subsection{Reliability and resource constraints}
Confidence estimation of LLM outputs is an important area of research for LLM reliability and trustworthiness \cite{geng2024survey}.
For example, semantic density estimates response confidence from the distribution of sampled answers in semantic space \cite{qiu2024density}.
However, although a confidence score can be useful for selecting the best among a set of answers, it is not on its own sharp enough to establish whether a subproblem answer supplies compatible inputs for the next subproblem.
To sharpen reliability, {\concord} exploits three types of subproblem answer evaluation: response agreement (confidence estimation), verifier scores, and dependency checks.

Resource allocation must account for both answer assessment and decomposition \cite{liu2025select}. Research on inference-time computation found benefits from adapting effort to problem difficulty \cite{snell2025scaling}. Budget-aware evaluations showed the importance of comparing reasoning strategies at equivalent resource levels \cite{wang2024budget}.
For long-horizon execution, allocating more effort to an answer also leaves less budget for later subproblems.
An open question is how to subproblem size and execution effort can be adapted to maintain acceptable accuracy over the full horizon.
{\concord} enables theoretical analysis showing how a conditional accuracy bound can be maintained under a cost model capturing execution, coordination, and additional search (MCTS).
The controller enforces the budget through limits on MCTS rollouts and model calls. These mechanisms support the theoretical and empirical analysis of configurations under resource constraints.

\section{Method}
\label{sec:method}
{\concord} approaches the reliability and cost trade-off in long-horizon tasks by combining a task-specific decomposition policy with MCTS over partial solutions.
The decomposition policy determines how much work a subproblem contains, and the search controller allocates exploration among the candidate continuations in each subproblem.
The following subsections describe the decomposition and execution state, confidence estimation of candidate answers, and tree search for further exploration among candidate answers while keeping execution under resource limits.

\subsection{Decomposition and execution state}
\label{sec:operators}
Consider a finite task with initial state $x_0$ and $T$ ordered steps. Step $t$ has a deterministic target transition $f_t$ and task-defined complexity $\chi_t\geq0$:
\begin{equation}
x_t=f_t(x_{t-1}),\qquad t=1,\ldots,T,\qquad y^\star=h(x_T),
\label{eq:general-task}
\end{equation}
where $h$ extracts the output. Following MAKER's sequence-of-steps view \cite{meyerson2025maker}, {\concord} permits variable block sizes and complexity profiles. The transferable state contains all information later steps require, including history when necessary. The task interface supplies block inputs and preserves target transitions under composition. A task-family parameter $d$ gives a known step-complexity bound $\chi_t\leq\overline\chi(d)$, separately from horizon $T$. The interface defines complexity and $d$; neither specifies inference cost or LLM reliability.

A block $[i,j]$ applies $F_{i:j}=f_j\circ\cdots\circ f_i$ with size $g=j-i+1$ and profile $(\chi_i,\ldots,\chi_j)$. Equal-size blocks can require different work. The recursive policy sends an unresolved subproblem and available predecessor answers to a splitter. The splitter keeps the subproblem or returns smaller ordered subproblems with dependency references. The interface defines their ranges and complete coverage. Recursion stops at direct execution, a depth or decomposition-call limit, or an optional short-question heuristic. The resulting leaves can contain several steps; granularity counts steps per executor call. The interface constructs leaf inputs from original inputs and predecessor answers. An LLM samples answers, and a task-specific rule composes child answers into parent candidates. A dependency graph records answer transfers. The explicit-graph policy retains supplied groupings and selects the first unresolved node with available predecessors in stable topological order.

A completed execution induces boundaries $0=t_0<\cdots<t_m=T$ and accepted blocks of size $g_\ell=t_\ell-t_{\ell-1}$. Execution with selected model answers, denoted by $\widehat F$, gives
\begin{equation}
\widehat S_0=x_0,\qquad
\widehat S_\ell=\widehat F_{t_{\ell-1}+1:t_\ell}(\widehat S_{\ell-1}),
\qquad \sum_{\ell=1}^{m}g_\ell=T.
\label{eq:block-path}
\end{equation}
Complete ordered coverage, unchanged state transfer, and correct block answers imply $\widehat S_\ell=x_{t_\ell}$ and $h(\widehat S_m)=y^\star$ by induction (Appendix~\ref{app:proofs}). The argument assumes correct execution rather than guaranteeing LLM answers. Decomposition and MCTS represent separate choices: a search state $s$ stores resolved subproblems and selected answers. An expansion can split, execute, and compose a whole block before exposing candidate continuations.

\subsection{Confidence from candidate responses}
\label{sec:confidence}
For subproblem $q$, the executor samples $K\geq1$ responses $r_1,\ldots,r_K$ and clusters equivalent answers into meaning classes $\mathcal C$ \cite{kuhn2023semantic}. Embedding similarity selects pairs for agreement checks, reducing provider requests. Each class retains the response with greatest mean agreement with its members. Classes merge paraphrases while preserving alternative continuations. Let response weights $w_i\geq0$ satisfy $\sum_iw_i=1$. Let $k_{ij}\in[0,1]$ measure response agreement and $v_i\in[0,1]$ denote verifier assessment of $r_i$ for $q$. Inspired by semantic density \cite{qiu2024density}, {\concord} computes:
\begin{equation}
D_i=\sum_{j=1}^{K}w_jk_{ij},\qquad
U(c)=\frac{1}{|c|}\sum_{i\in c}\bigl[\alpha D_i+(1-\alpha)v_i\bigr],
\qquad P(c)=\left(\sum_{i\in c}w_i\right)U(c),
\label{eq:confidence}
\end{equation}
where $c\in\mathcal C$ and $\alpha\in[0,1]$. The quality score $U(c)$ mixes batch support $D_i$ with verification because agreement can reinforce shared errors. The prior $P(c)$ weights quality by class mass and considered as a heuristic for further decomposition.

{\concord} normalizes length-adjusted likelihoods when token probabilities exist \cite{qiu2024density}. Otherwise, it distributes smoothed class frequencies uniformly within each class (Appendix~\ref{app:search-details}). Length adjustment reduces penalties for longer responses; smoothing moderates small-batch frequency differences. The agreement matrix has unit diagonal and zero for unqueried pairs, yielding a partial estimate. With $K=1$, $D_1=1$ supplies no cross-response evidence. Verification and dependency checks provide separate assessments.

\subsection{Tree search and dependency checks}
\label{sec:search}
Each instantiated class creates a child with an extended answer history and scores $U$ and $P$. Each node stores a visit count $n$ and value $Q$ updated from explored descendants. For child $c$ of $s$, {\concord} uses PUCT-style selection \cite{silver2017go}:
\begin{equation}
Q(c)+c_{\mathrm{exp}}P(c)
\frac{\sqrt{\max\{1,\sum_{u\in\operatorname{ch}(s)}n(u)\}}}{1+n(c)},
\label{eq:selection}
\end{equation}
where $\operatorname{ch}(s)$ contains instantiated children and $c_{\mathrm{exp}}>0$ controls exploration. The prior guides early exploration, while visits reduce a child's bonus relative to its siblings. {\concord} uses unnormalized priors with $\sum_cP(c)\leq1$, so total prior mass affects exploration strength. The adaptation supplies no new exploration principle or convergence guarantee. Progressive widening permits $\lfloor\kappa\max\{1,n(s)\}^{\beta}\rfloor$ children, with $\kappa\geq1$ and $0<\beta<1$. The controller instantiates the highest-prior available class when permitted; otherwise, it follows Equation~\ref{eq:selection}. Each rollout is one search iteration and adds at most one outer node. Candidate batches remain cached, and recursive expansion can require several model calls.

After expansion, the controller checks predecessor references and transferred answers against task-defined constraints as inputs become available. Let $\sigma(s)\in[0,1]$ denote the largest recorded violation severity. The controller terminates branches with positive severity and assigns value zero. Otherwise, the controller assigns local value $U(s)$. Backup increments ancestor visits and takes the maximum child value among children with at least $n_{\min}$ visits. An ancestor retains its local score when no child qualifies. The threshold delays propagation from new children, but cached scores permit repeated visits without independent verification or removal of maximization bias (Appendix~\ref{app:search-details}).

The rollout limit $N$ and outer depth limit bound search effort. Model-call accounting includes decomposition, execution, verification, and composition. The controller checks the call limit after each rollout, allowing batch overruns; a score-improvement heuristic can also stop search. The controller returns the highest-valued reached terminal passing dependency checks, favoring shallower ties. It reports rejection when all reached terminals fail checks and a partial result when none exists. Depth-limited terminals can remain incomplete: success requires complete coverage and a valid final answer. Algorithm~\ref{alg:concord} summarizes the controller.



\section{Theoretical Analysis: Solvability and Scalability}
\label{sec:theory}
The analysis gives sufficient conditions for meeting an accuracy target and a monetary budget on ordered tasks with horizon $T$ and complexity parameter $d$. The conditions concern the complete procedure, including decomposition and answer selection. The following subsections relate selected-block reliability to final-answer accuracy, determine the error allowance at a chosen granularity, and account for the cost of execution and search.
\subsection{From block reliability to final-answer accuracy}
Fix a distribution over tasks with horizon $T$ and complexity parameter $d$. Let $y^\star=h(x_T)$ be the target output, and let $\widehat y$ be {\concord}'s returned output. An attempt with no valid output counts as a failure. Let $E_0$ denote completion with a valid ordered partition and correct input and state transfer. Assume $\Pr(E_0)\geq1-\eta$. The parameter $\eta\in[0,1]$ bounds failures of completion or structural validity, including omitted steps and incorrect predecessor references. It is neither a decomposition accuracy score nor an answer-error probability. A procedure which guarantees completion and valid structure can set $\eta=0$; otherwise, the analysis requires a justified bound for the chosen configuration.

Suppose every completed execution contains at most $m$ accepted blocks. Let $\epsilon\in[0,1]$ bound each selected block's error probability, conditional on $E_0$ and correctness of all preceding accepted blocks. The bound must cover the histories and block sizes produced by the complete selection procedure. For an execution with fewer than $m$ blocks, append error-free empty blocks for the analysis.

\begin{proposition}[Conditional final-answer accuracy]
\label{prop:reliability}
Under the completion, structural-validity, and conditional block-error assumptions,
\begin{equation}
\Pr(\widehat y=y^\star)\geq(1-\eta)(1-\epsilon)^m.
\label{eq:reliability}
\end{equation}
\end{proposition}
The chain rule bounds the probability of valid completion and correct execution of every accepted block. Correct block composition then yields the target output. The conditional assumptions permit dependent block errors. Successful outputs after intermediate errors can only increase final-answer accuracy above the bound.

Equation~\ref{eq:reliability} applies the standard multiplication of conditional success probabilities. Sinha et al. analyzed the expression $p^T$ under constant independent step accuracy and no self-correction \cite{sinha2026illusion}. MAKER also related subtask success probabilities to full-task reliability before introducing voting \cite{meyerson2025maker}. Setting $\eta=0$ and $p=1-\epsilon$ gives the familiar $p^m$ expression as a lower bound. The analysis uses the standard argument to connect {\concord}'s selected-block errors, structural failures, and costs.

\subsection{Granularity and the required block reliability}
Let $1-\delta$ be the target final-answer accuracy, with $0\leq\eta<\delta<1$. Consider blocks of size $g$, except for a possibly shorter final block, so $m=\lceil T/g\rceil$. Let $\epsilon_T(g,d,K,N)$ bound the selected-block conditional error for the specified task distribution and procedure. Here $K$ is the candidate sample count and $N$ is the rollout limit. The error bound must cover the shorter final block and all relevant selection histories. Solving Equation~\ref{eq:reliability} for the permissible error gives
\begin{equation}
\epsilon_T(g,d,K,N)\leq
\epsilon_\star(m,\delta,\eta)
:=1-\left(\frac{1-\delta}{1-\eta}\right)^{1/m},
\qquad m=\lceil T/g\rceil.
\label{eq:design}
\end{equation}
The exact condition gives a per-block error allowance for the chosen horizon and accuracy target. Adaptive partitions also satisfy Equation~\ref{eq:reliability} when $m$ bounds their block count and $\epsilon$ bounds all their selected-block errors.

{For practical use, $\eta$ and the selected-block error bound $\epsilon_T(g,d,K,N)$ must be estimated for the target distribution and complete selection procedure, for example on representative held-out tasks with known intermediate states and uncertainty estimates that account for dependence between accepted blocks.

Larger blocks reduce the number of required answers but can increase selected-block error. More samples or rollouts help the sufficient guarantee only when they reduce the relevant error bounds. Both $\epsilon$ and $\eta$ can depend on the horizon and the complete configuration. For fixed $\delta$ and $\eta$, the allowance $\epsilon_\star$ decreases on the order of $1/m$ as $m$ grows. Reliable scaling therefore requires a procedure which reduces selected-block error as the number of blocks increases.

\subsection{Monetary cost and the resource budget}
Define cost from the charges incurred during an attempt. Let $J$ be its number of model calls, and let $L_{jb}$ count tokens in billing category $b$ for call $j$. Let $\pi_{jb}$ be the applicable price per token. The disjoint categories distinguish ordinary input, output, and any separately priced cache usage. Let $C_0$ be setup cost and $C_{\mathrm{other}}$ include other charged resources, excluding setup and token charges. Total monetary cost is
\begin{equation}
C_{\mathrm{total}}=C_0+\sum_{j=1}^{J}\sum_{b\in\mathcal B}\pi_{jb}L_{jb}+C_{\mathrm{other}},
\qquad \mathbb E[C_{\mathrm{total}}]\leq B,
\label{eq:cost}
\end{equation}
where $\mathcal B$ is the set of billing categories and $B$ is the expected-cost budget. The expectation covers all attempts, including incomplete and incorrect outcomes. Call-specific token counts and rates account directly for differences in response length, model choice, and pricing. 

A completed-path cost model illustrates the effect of granularity. Allocate each charge exactly once among setup, accepted-block work, and remaining search work. Let $c_{\mathrm{coord}}\geq0$ be coordination cost per accepted block and $e_\ell$ its execution and checking cost. Let $C_{\mathrm{search}}\geq0$ contain the remaining charges, including rejected alternatives. For a fixed model and sampling configuration, suppose $e_\ell=a(d)g_\ell+b(d)$, where $a(d)>0$ and $b(d)\geq0$. Then a completed execution with blocks of size $g$ and a shorter final block when necessary has cost
\begin{equation}
\begin{aligned}
C_{\mathrm{total}}
&=C_0+\sum_{\ell=1}^{m}\bigl[c_{\mathrm{coord}}+e_\ell\bigr]+C_{\mathrm{search}}\\
&=C_0+a(d)T+[c_{\mathrm{coord}}+b(d)]\lceil T/g\rceil+C_{\mathrm{search}}.
\end{aligned}
\label{eq:affine-cost}
\end{equation}
The affine model assumes token charges grow linearly with block length at fixed $d$ and fixed execution settings. Repeated full-history prompts or changing sampling effort require a different cost model. Larger blocks reduce per-block overhead while retaining the cost of processing all $T$ steps.

A configuration meets the sufficient accuracy and expected-cost conditions when both Equations~\ref{eq:design} and~\ref{eq:cost} hold. The joint conditions support comparisons of granularity and execution effort when justified error bounds and cost estimates are available. The conditional scaling construction in Appendix~\ref{app:proofs} states additional error-reduction and work assumptions explicitly.

\section{Experiments}
\label{sec:experiments}

To empirically determine the effectiveness of {\concord}, experiments were run in a challenging long-horizon domain where even the most capable LLMs struggle.
The experiments compared final accuracy and cost across horizons and dimensions.
The following subsections define the task and evaluation metrics, describe the experimental setup, and comparisons of {\concord} to alternative approaches.

\subsection{Task and evaluation metrics}
\label{sec:benchmark}

An ideal benchmark for evaluating {\concord} would have the following properties: (1) the task horizon and per-step complexity should be controllable, to permit detailed behavioral analysis; (2) the space of possible decompositions should be enormous, so that an ideal decomposition cannot be known a priori; (3) state-of-the-art LLMs should fail miserably, establishing room for meaningful improvement; and (4) it should be inexpensive enough to run with an academic budget, to make future work accessible.  

To that end, in this paper, matrix-chain multiplication is used as a controlled domain for studying dependent execution under resource limits.
Earlier work on LLM execution used chains of $2\times2$ matrices to study sequential reasoning effort \cite{sinha2026illusion}.
This paper extends the domain to include parameters for horizon $T$ and dimension $d$. The task requires the final ordered product $M_T$ from the initial state $I_d$. Increasing $T$ adds dependent updates, while increasing $d$ increases the arithmetic work (i.e., complexity) per update. Modular reduction keeps state entries bounded as the chain grows, so that the per-step complexity remains bounded.
The task therefore isolates the impact decomposition and execution reliability under a bounded per-step complexity.

The evaluation measures exact final-matrix accuracy, mean recorded cost, and observed budget-constrained horizon. Final-matrix accuracy counts the fraction of observed outcomes whose returned matrix matches every entry of $M_T$.
At $d=1$, a zero factor makes every later exact product zero. Mean recorded cost measures USD per attempt, including incorrect returned answers. For system $\mathcal A$, let $\mathcal T_{\mathcal A,d}$ contain the tested horizons at dimension $d$. Let $\widehat p_{\mathcal A}(d,T)$ denote observed final-matrix accuracy and $\widehat C_{\mathcal A}(d,T)$ denote mean recorded cost. The observed budget-constrained horizon summarizes qualifying tested settings.
Comparisons must account for differences in tested grids and sample counts.
For a mean-cost budget $B$ and observed-accuracy threshold $\tau$, the metric takes the largest qualifying horizon, or zero if none qualifies:
\begin{equation}
\widehat H_{\mathcal A}(B,d;\tau)=\max\left(\{0\}\cup
\{T\in\mathcal T_{\mathcal A,d}:\widehat C_{\mathcal A}(d,T)\leq B,
\ \widehat p_{\mathcal A}(d,T)\geq\tau\}\right).
\label{eq:frontier}
\end{equation}

\subsection{Experimental setup}
The experiments used arithmetic modulo 97 and dimensions $d\in\{1,2,3\}$.
Comparisons were run for five horizons $T\in\{12,25,50,100,200\}$.
Three independent trials were run for each $(d, T)$ pair, for a total of 45 runs.
To save compute, horizons shared prefixes of the same chain within each dimension. The recursive specialization used one MCTS rollout per subproblem (Appendix~\ref{app:pipeline}).
Its Opus-4.8 was used for execution, Sonnet-5 for decomposition, and Haiku-4.5 for verification. 

The monolithic baselines used independent chains for the set budget: eight per $(d, T)$ pair for Opus-4.8 at $d=1,2$, six at $d=3$, and five planned chains per dimension for GPT-5.5. Each model processed one matrix per turn and continued from its parsed state, while {\concord} received the full sequence. Recorded implementations of ARIES \cite{gimenes2025aries}, Graph of Thoughts \cite{besta2023got}, and Select-Then-Decompose \cite{liu2025select} supplied ten-chain aggregates. Their horizons were set for the given budget as $\{100,400,1600\}$ at $d=1$, $\{50,100,200\}$ at $d=2$, and $\{10,20,50\}$ at $d=3$.
Recorded costs used the study's cache-aware price assumptions and an estimated GPT rate. Cells with incomplete monolithic traces used only traces reaching the target horizon and reported missing outcomes separately. The evaluation counted their returned matrices; full traces remain necessary to resolve the status.

\paragraph{Ablation study.}
To understand the impact of individual components of {\concord}, we have conducted an ablation study that used 40 new independent ordered matrix-product chains over $\mathbb{F}_{97}$, ten each at $(d,T)\in\{(2,25),(2,50),(3,25),(3,50)\}$. Every chain was assigned the same 14 prespecified {\concord} components, including the full pipeline, with \texttt{gpt-5.4-mini} used for all model-backed roles to reduce the impact of individual model. The primary endpoint is exact final-matrix accuracy among initiated attempts, and the same model's response is evaluated for each component for the same input matrix chain. Actual role and branch activity, discordant task pairs, physical requests, and token-priced USD estimates are reported alongside accuracy. Across the 40 frozen non-scalar inputs, 12 final products are rank-deficient, and none is the all-zero matrix, so the scalar absorbing-zero concern does not directly transfer to this dataset.

\subsection{Results}

{\concord} returned $3/3$ correct final matrices at every scalar horizon and at $T=12,25$ in every dimension.
{\concord} exceeded GPT's observed accuracy throughout $d=2$ and after $T=12$ at $d=3$. Opus retained higher accuracy in several larger-dimension cells. {\concord} cost more than Opus at $T=12$ in every dimension but less at $T=200$ (Figure~\ref{fig:cost}). At $T=200$, {\concord} cost approximately \$0.48, \$1.94, and \$3.10 for $d=1,2,3$, respectively. The amounts were 0.42, 0.89, and 0.79 times the corresponding Opus costs.

Table~\ref{tab:interim-components} presents an ablation study of {\concord} across three major components: adaptive decomposition, MCTS-based search, and evaluation. Adaptive decomposition exhibits the largest average performance degradation ($-26.9\%$), particularly when cross-boundary state transfer or deterministic composition is removed (both $-65.5\%$), highlighting the importance of preserving intermediate-state consistency. MCTS-based search shows an average reduction of $14.5\%$, with confidence and response agreement contributing the largest individual effects (both $-34.5\%$), while removing the dependency gate produces no observed change. Evaluation mechanisms have a comparatively limited average effect ($-3.4\%$), with individual verifier ablations causing reductions of at most $6.9\%$. Overall, these results suggest that reliable state propagation and confidence-guided candidate selection are the primary contributors to {\concord}'s performance in the evaluated setting, whereas the incremental benefits of internal verification are less pronounced.

\begin{table*}[t]
\begingroup
\centering\scriptsize
\setlength{\tabcolsep}{1.8pt}
\begin{tabular}{c l p{6.4cm} r r r}
\toprule
Component & Constraint & Intervention & Diff (\%) & Cost (\$) & Requests \\
\midrule

\multirow{12}{*}{\rotatebox{90}{Adaptive Decomposition}}
& FIXED G2
& Replaces adaptive decomposition with a fixed block size of $g=2$.
& -10.3 & 0.1147 & 2,133 \\

& FIXED G5
& Replaces adaptive decomposition with a fixed block size of $g=5$.
& -6.9 & 0.0991 & 906 \\

& NO CROSS BOUNDARY
& Removes the preceding accepted state from downstream executor prompts, breaking explicit state transfer across blocks.
& -65.5 & 0.0815 & 3,010 \\

& MODEL COMPOSITION
& Replaces deterministic composition of completed ranges with model-based composition, introducing an additional stochastic transformation.
& -65.5 & 0.1528 & 3,266 \\

& INLINE SOURCE
& Uses model-transcribed source blocks instead of the structured source representation used by the full pipeline.
& -13.8 & 0.1491 & 3,435 \\

& \textbf{Average component effect}
& -- & \textbf{-26.9} & -- & -- \\

\midrule

\multirow{10}{*}{\rotatebox{90}{Search with MCTS}}
& NO SEARCH
& Bypasses the outer search controller and directly executes the recursive continuation.
& -10.3 & 0.1361 & 2,775 \\

& NO CONFIDENCE
& Removes the confidence signal used to rank candidate continuations.
& -34.5 & 0.1367 & 2,828 \\

& NO AGREEMENT
& Removes response agreement from candidate scoring.
& -34.5  & 0.1353 & 2,717 \\

& NO DEPENDENCY GATE
& Disables rejection of candidates whose state is inconsistent with the preceding accepted state.
& 0.0 & 0.1349 & 2,756 \\

& K1
& Restricts each executor decision to one candidate, eliminating selection among multiple executor responses.
& -13.8 & 0.0593 & 1,582 \\

& \textbf{Average component effect}
& --
& \textbf{-14.5} & -- & -- \\

\midrule

\multirow{7}{*}{\rotatebox{90}{Evaluation}}
& NO LEAF VERIFIER
& Removes verification of executor outputs at the leaf level.
& 0.0 & 0.1308 & 2,084 \\

& NO BLOCK VERIFIER
& Removes block-level verification after composition. In the measured FULL traces, however, this verifier was not invoked.
& -6.9 & 0.1362 & 2,785 \\

& NO INTERNAL VERIFIERS
& Removes all internal verification signals while retaining the remaining execution pipeline.
& -3.4 & 0.1305 & 2,027 \\

& \textbf{Average component effect}
& -- 
& \textbf{-3.4} & -- & -- \\

\bottomrule
\end{tabular}

\caption{
Component analysis of {\concord} over fully paired tasks. Constraints are
grouped by the major mechanism they modify: adaptive decomposition, Search MCTS, and Evaluation. The reported percentage difference is compared to the full {\concord} pipeline. The constraints negatively impacting the overall performance are the ones kept for the reported experiments.
}
\label{tab:interim-components}
\endgroup
\end{table*}

\begin{figure}[t]
\centering
\begin{subfigure}{.32\linewidth}
\includegraphics[width=\linewidth]{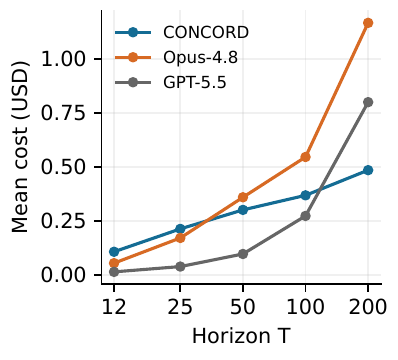}
\caption{Dimension $d=1$.}
\end{subfigure}\hfill
\begin{subfigure}{.32\linewidth}
\includegraphics[width=\linewidth]{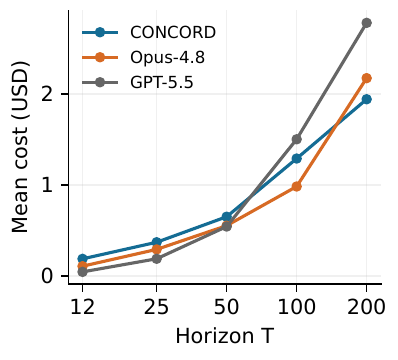}
\caption{Dimension $d=2$.}
\end{subfigure}\hfill
\begin{subfigure}{.32\linewidth}
\includegraphics[width=\linewidth]{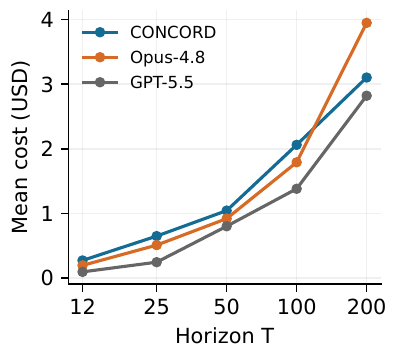}
\caption{Dimension $d=3$.}
\end{subfigure}
\caption{{\concord} used three repetitions of one chain, Opus used eight, eight, and six chains, and GPT used five planned chains, with four observed in the marked incomplete cells. Costs include incorrect returned answers and {\concord} runs carrying the truncation status.}
\label{fig:cost}
\end{figure}

At $d=1,T=200$, {\concord} and Opus achieved perfect observed final-matrix accuracy. Mean cost divided by observed accuracy was approximately \$2.91 versus \$2.49 at $d=2$, and \$9.31 versus \$4.74 at $d=3$, for {\concord} and Opus respectively. Interpreting the ratios as expected retry costs requires stable success probabilities. Log-log cost fits over the five horizons gave {\concord} exponents of 0.51, 0.84, and 0.86, versus 1.04, 1.03, and 1.04 for Opus.

\paragraph{Observed horizon under a budget.}
On the five-point grid $T\in\{12,25,50,100,200\}$, {\concord} reached $T=200$ for the scalar task with $3/3$ correct outcomes at \$0.485. Under the same \$0.50 mean-cost budget and 100\% observed final-matrix accuracy requirement, GPT reached the longest qualifying monolithic horizon, $T=100$, with $5/5$ correct outcomes at \$0.273. The twofold result applies to the five-point grid; scalar zero factors can erase intermediate errors. At $\tau=0.5$ and $T\leq200$, Table~\ref{tab:frontier} reports dimension-dependent differences. At $d=2$ under \$2, {\concord} reached $T=200$, while Opus and Graph of Thoughts reached $T=100$. At $d=3$, the table reports {\concord} horizons of 50 and 100 under \$2 and \$4, respectively, compared with Opus horizons of 25 and 50. The decomposition baselines reached at most 20 and 50 under the corresponding budgets. The reporting cap retained only $T=100$ for scalar decomposition baselines, although Graph of Thoughts and Select-Then-Decompose each returned $10/10$ correct outcomes at $T=1600$ in the full records. {\concord} extended the observed budget-constrained horizon in selected pilot settings, and its lower per-attempt costs variably translate into lower costs per correct answer. 

\begin{table}[t]
\centering
\small
\setlength{\tabcolsep}{4pt}
\begin{tabular}{l|rrr|rrr|r}
\toprule
 & \multicolumn{3}{c|}{\$2 per problem} & \multicolumn{3}{c|}{\$4 per problem} & LonCOT \\
System & $d=1$ & $d=2$ & $d=3$ & $d=1$ & $d=2$ & $d=3$ & \#Tasks\\
\midrule
{\concord} (Ours) & 200 &  \textbf{200} &  \textbf{50} &  200 & 200 &  \textbf{100} & \textbf{6} \\
Opus-4.8 & 200 & 100 & 25 & 200 & 200 & 50 & 0 \\
GPT-5.5 & 200 & 12 & 12 & 200 & 12 & 12 & 0  \\
ARIES \cite{gimenes2025aries} & 100 & 0 & 10 & 100 & 100 & 50& - \\
Graph of Thoughts \cite{besta2023got} & 100 & 100 & 20 & 100 & 100 & 20 & - \\
Select-Then-Decompose \cite{liu2025select} & 100 & 0 & 20 & 100 & 0 & 20 & - \\
\bottomrule
\end{tabular}
\caption{Comparative analysis of {\concord} with monolithic and SOTA approaches for solved number of fixed-budget matrix chains and LongCoT\cite{motwani2026longcot} Computer Science tasks validates the effectiveness and generalizability.}
\label{tab:frontier}
\end{table}

{\concord} treats the size of a subproblem as an execution decision, alongside the effort spent exploring candidate answers (Section~\ref{sec:method}). The analysis explains the resulting trade-off: larger blocks reduce coordination overhead but can require more effort to execute reliably (Section~\ref{sec:theory}). Under stated assumptions, the accuracy and cost conditions identify configurations capable of meeting a final-answer accuracy target within an expected-cost budget. The practical implication is to choose decomposition and search effort together, using justified error bounds and cost estimates rather than subproblem size alone (Equations~\ref{eq:design} and~\ref{eq:cost}). Prior work on difficulty-dependent inference supports adaptive resource allocation, while {\concord} raises the further question of how to allocate effort across dependent subproblems \cite{snell2025scaling}.

The matrix-chain experiments provide preliminary evidence for the framework, with important limits (Section~\ref{sec:experiments}). The pilot repeated one chain per dimension, used one MCTS rollout per subproblem, and compared systems under same protocols. The measured results support conclusions about the tested configurations; broader applications remain proposals.

\section{Discussion and Conclusion}
\label{sec:conclusion}

{\concord} addresses a central challenge in long-horizon execution: organizing dependent tasks to meet accuracy and cost requirements \citep{meyerson2025maker,kapoor2024agents}. Select-Then-Decompose established the value of adapting decomposition to task characteristics and resource demands \citep{liu2025select}. {\concord} combines variable-size subproblems with confidence-guided MCTS and dependency checks. Its analysis connects block reliability and structural validity to final-answer accuracy under explicit assumptions. The resulting framework supports reasoning about the resources required for reliable execution. The matrix-chain pilot identified promising accuracy--cost trade-offs, although the one-rollout configuration and differing baseline protocols leave the benefits of repeated search unmeasured.

The broader practical promise of {\concord} is to make complex automated workflows more accessible under limited resources. For example, a research assistant could coordinate data collection, computational analysis, and report preparation through subproblems with explicit dependencies. Task-specific tools could execute calculations \citep{khot2023decomposed}, while checks could assess intermediate outputs before later stages use them \citep{lightman2024verify}. If application studies establish reliable execution at lower cost, small research teams and public-interest organizations could undertake more extensive analyses within existing budgets. Reducing manual coordination could also leave people more time for interpretation and decisions requiring human judgment.

Future work will develop practical applications through grounded execution and controlled evaluation. SayCan connected language planning to executable robot skills \citep{ahn2022can}, while ReAct combined reasoning with actions and external feedback \citep{yao2023react}. {\concord} could complement these approaches by grouping dependent operations and exploring alternative partial solutions within resource limits. Potential applications include coordinating robot skills and managing workflows involving information retrieval and computational tools. Each application requires explicit state transfer and task-specific checks. Evaluations across independent tasks will measure intermediate correctness and search benefits \citep{lightman2024verify,kapoor2024agents}, while calibrated error estimates will guide resource allocation \citep{snell2025scaling}.

{\concord} provides a framework for connecting decomposition and search decisions to the reliability and cost of long-horizon execution. Its broader contribution is a basis for designing execution procedures around explicit accuracy targets and resource constraints. Further validation can turn the conditional analysis and initial empirical evidence into practical guidance for longer, more varied tasks.

\subsection*{AI use statement}
In this work, we used generative AI tools to assist with drafting, grammar-checking, lexical consistency, and maintaining content coherence. We did not use generative AI tools to develop the theoretical and empirical analysis. Additionally, we used generative AI tools for manuscript organization, literature identification, figure and table generation, and writing analysis code. After completing author review, we carefully reviewed all AI-assisted work. We checked mathematical claims and proofs against their assumptions, verified reported results against experimental records, checked citations against original sources, and tested AI-assisted analysis code. We take responsibility for the final content of this work, including text, claims, or artifacts produced with the aid of generative AI.




\subsubsection*{Reproducibility statement}

Code, evaluation harnesses, figure and analysis scripts, and the saved per-generation label records are available at \url{https://anonymous.4open.science/r/ConCord-1E6B}. The appendices give metric definitions, model and judge identifiers, training settings, prompt templates, data construction, and the analysis procedures.



\bibliography{iclr2027_conference}
\bibliographystyle{iclr2027_conference}

\appendix
\section{Matrix-chain execution specialization}
\label{app:pipeline}
The matrix-chain experiments used an additional recursive pipeline within the {\concord} project. The specialization exposes the range-resolution and state-composition operators described in Section~\ref{sec:operators}. The recursive pipeline supplies an expansion policy to the same MCTS controller. The following details identify the expansion procedure used in the measured runs.

\subsection{Configuration and execution order}
All 45 supplied {\concord} runs recorded \texttt{solver=pipeline} and one rollout. The final configuration set a maximum split depth of 3, at most 5 children per split, a per-node call ceiling of 600, and one executor sample per leaf. The short-question stopping heuristic was disabled during the study. The splitter emitted inclusive input ranges and dependency references. A source resolver supplied the original matrix values and specified multiplication with the incoming state on the left.

The pipeline recursively partitioned blocks and executed leaves in dependency order. A later leaf consumed the earlier leaf's returned state. Composite answers used the result from the child covering the largest input index. When the deterministic resolver returned an answer, the implementation bypassed the block-level language-model combiner and its verifier. Leaf verification remained active. When the resolver lacked the required child answer, the implementation could fall back to the language-model combination path. The deterministic result established the assembly rule; arithmetic correctness still depended on the executor and the incoming state.

The depth cap permitted leaves containing multiple factors. For example, the $d=1,T=200$ runs recorded 50 or 51 executor calls. Such counts are compatible with grouped factors, while complete leaf-span traces are needed to reconstruct the full distribution of leaf sizes. The measurements provide no controlled comparison between the resulting granularity and an optimal fixed granularity.

The configuration also contained general MCTS parameters, including a nominal budget of 64, an exploration coefficient of 3, and a minimum child visit count of 3. The solver field identifies the recursive expansion policy, and the one-rollout records limit the extent of tree exploration. The matrix-chain results therefore supply evidence for the recursive specialization within the controller. Experiments varying the general search controller are needed to measure its separate contribution.

\begin{algorithm}[t]
\caption{{\concord} search with a task-specific expansion policy}
\label{alg:concord}
\small
\begin{algorithmic}[1]
\Require Task, dependency graph, expansion policy, sample count $K$, rollout limit $N$, depth and call limits
\State Initialize root $s_0$ with empty answers; initialize terminal set $\mathcal T$
\For{$r=1,\ldots,N$}
    \State Descend from $s_0$ using Equation~\ref{eq:selection} until a terminal or expandable node $s$
    \If{$s$ is expandable}
        \State Obtain or reuse a candidate batch from the expansion policy at $s$
        \State Group responses; compute $U(c)$ and $P(c)$ using Equation~\ref{eq:confidence}
        \State If widening permits, instantiate one available class and set $s$ to the new child
    \EndIf
    \State Apply task termination and depth rules to $s$
    \State Evaluate applicable dependencies to obtain $\sigma(s)$
    \If{$\sigma(s)>0$}
        \State Mark $s$ terminal-rejected; set $V\gets0$
    \Else
        \State Set $V\gets U(s)$
    \EndIf
    \State Increment $n(s)$ and set $Q(s)\gets V$; back up to the root
    \State Record $s$ in $\mathcal T$ if terminal; update costs and stopping statistics
    \If{call limit exceeded or score-improvement stopping rule fires}
        \State Record stopping status and break
    \EndIf
\EndFor
\State Return the highest-valued terminal passing the dependency checks, or the recorded rejection/partial result
\end{algorithmic}
\end{algorithm}

\clearpage
\section{Search implementation and resource accounting}
\label{app:search-details}
The implementation separates the search controller from its expansion policy. The following details specify response weighting, value propagation, and stopping behavior so the main algorithm can be related to the supplied code. The complexity bounds account for the implemented candidate comparisons and distinguish search-tree size from work inside a recursive expansion.

\subsection{Response weights and class representatives}
When token log probabilities are available, let $L_i\geq1$ be the response length and $\ell_{it}$ its token log probability. The normalized response weight is
\begin{equation}
\widetilde w_i=\exp\left(\frac{1}{L_i}\sum_{t=1}^{L_i}\ell_{it}\right),
\qquad w_i=\frac{\widetilde w_i}{\sum_{j=1}^{K}\widetilde w_j}.
\label{eq:weights-likelihood}
\end{equation}
The length normalization reduces the direct dependence of a sequence likelihood on its length. These weights summarize model likelihoods and require separate calibration before interpretation as correctness probabilities. If a response lacks token probabilities, the implementation uses a raw weight of one before normalization; a zero total weight triggers uniform weights.

When token probabilities are unavailable, let $J=|\mathcal C|$ be the number of nonempty meaning classes and let $a_{\mathrm L}\geq0$ be a smoothing constant. A class $c$ with $|c|$ responses receives mass $\mu(c)$, distributed equally among its members:
\begin{equation}
\mu(c)=\frac{|c|+a_{\mathrm L}}{K+a_{\mathrm L}J},\qquad
w_i=\frac{\mu(c)}{|c|}\quad(i\in c).
\label{eq:weights-frequency}
\end{equation}
Since the classes partition the $K$ responses, $\sum_c\mu(c)=1$ and $\sum_iw_i=1$. Equation~\ref{eq:confidence} then gives $0\leq D_i,U(c),P(c)\leq1$ and $\sum_cP(c)\leq1$. The implementation uses the unnormalized class priors in the selection score. Their total magnitude consequently affects the strength of exploration along with $c_{\mathrm{exp}}$.

The clustering procedure first groups response embeddings, then confirms selected pairs using the configured agreement kernel. Each class is represented by the response with the greatest mean agreement with its class members. The stored kernel matrix has unit diagonal and zero entries for unqueried pairs. Computing density from the stored matrix therefore uses a partial agreement estimate. The available implementation supports configurable embedding and kernel providers and defaults to lexical providers when replacements are absent.

\subsection{Backup, depth, and termination}
After evaluating a visited node $s$, the controller increments $n(s)$ and sets its value to the evaluated score. It then visits ancestors in reverse path order. Define the eligible children of an ancestor $u$ as $\mathcal E(u)=\{c\in\operatorname{ch}(u):n(c)\geq n_{\min}\}$. The default backup is
\begin{equation}
Q(u)=
\begin{cases}
\max_{c\in\mathcal E(u)}Q(c),&\mathcal E(u)\ne\varnothing,\\
U(u),&\mathcal E(u)=\varnothing.
\end{cases}
\label{eq:backup}
\end{equation}
The root starts with local score zero. Repeated visits can reuse a cached evaluation, so the visit count measures search activity rather than independent verification trials. The guard delays a child's influence on its parent; controlling maximization bias requires additional assumptions on score errors.

Let $G'$ be the condensed dependency graph, $L_{G'}$ its longest path length in edges, $s_D\geq0$ a depth slack, and $J_{\mathrm{call}}$ a nominal call limit. The adaptive depth heuristic used by the implementation is
\begin{equation}
D_{\max}=\max\left\{1,\min\left\{L_{G'}+s_D,
\max\left\{1,\left\lfloor\frac{J_{\mathrm{call}}}{K}\right\rfloor\right\}\right\}\right\}.
\label{eq:depth-heuristic}
\end{equation}
The current configuration reuses the rollout-limit value for $J_{\mathrm{call}}$. The notation separates the two roles because a rollout can require several calls. The depth estimate is heuristic: graph critical-path length differs from the number of subproblems resolved along a sequential search path, and verification or recursive expansion can cost more than $K$ calls. A depth cap can therefore stop an incomplete path. Completion belongs to the structural event $E_0$ in the reliability analysis.

For online stopping, let $U_z^\star$ be the largest local score observed at search depth $z$. When scores are available at adjacent depths, the gain estimate is $\widehat\Delta_z=U_z^\star-U_{z-1}^\star$. In adaptive mode, the implementation considers stopping after depth $D_{\max}$ has been reached somewhere in the tree and at least $\max\{8,\lfloor N/4\rfloor\}$ rollouts have completed. It stops when $\widehat\Delta_z<\lambda\max\{1,K\}$, with $\lambda\geq0$ expressing the minimum score gain per estimated call. The estimate compares scores at different depths and serves as a heuristic. The measured call limit is checked after each rollout, so stopping can occur after a batch has crossed the limit.

The explicit-graph decomposer selects the first unresolved node with resolved predecessors in a stable topological order. Its granularity argument is currently an interface parameter and leaves the graph-defined grouping unchanged. The recursive expansion policy instead obtains a split tree from a language-model splitter and executes its leaves in dependency order. Consequently, task-dependent grouping comes from the expansion policy, and the current explicit-graph implementation supplies no evidence of confidence-driven optimization over numerical matrix block sizes. Algorithm~\ref{alg:concord} describes the shared controller; the recorded matrix runs exercised the recursive policy with one rollout.

\subsection{Search work and memory}
At most one child is instantiated in each rollout, so $N$ rollouts create at most $N+1$ search nodes including the root. Progressive widening gives at most $W_N=\lfloor\kappa\max\{1,N\}^{\beta}\rfloor$ children per node. Selection and backup scan child sets along paths of depth at most $D_{\max}$, giving $O(ND_{\max}W_N)$ controller work under constant-time node access. The bound concerns the outer search tree; a recursive expansion can generate a separate internal split tree.

For a flat expansion batch, $K$ executor samples require generation, embedding, and verification. The supplied clustering implementation performs dense embedding comparisons and can query $O(K^2)$ agreement pairs in the worst case. If $H$ bounds embedding dimension and $c_{\mathrm{gen}},c_{\mathrm{emb}},c_{\mathrm{ver}},c_{\mathrm{pair}}$ bound work per generation, embedding, verification, and agreement query, respectively, a conservative per-batch bound is
\begin{equation}
W_{\mathrm{batch}}=O\left(K(c_{\mathrm{gen}}+c_{\mathrm{emb}}+c_{\mathrm{ver}})+K^2(H+c_{\mathrm{pair}})\right).
\label{eq:batch-work}
\end{equation}
Input lengths, token limits, graph operations, and state copying must be included in the corresponding work terms. Each rollout invokes at most one node-expansion operation, which requests at most two flat candidate batches, including its refill path. Thus the flat-policy work is bounded by $O(ND_{\max}W_N+NW_{\mathrm{batch}})$ plus graph construction, decomposition, gating, and state-management work. For the recursive policy, the actual internal calls replace the flat-batch term. Stored search nodes are $O(N)$, while response queues, kernel matrices, answer histories, caches, and internal split trees contribute additional memory.

\section{Proofs and interpretation of the analysis}
\label{app:proofs}
The proofs connect exact block composition, accepted-answer errors, and total resource requirements. All probability claims concern the execution selected by the complete policy, including search and answer selection. The final scalability construction makes explicit the local error-reduction assumption required to maintain accuracy at increasing horizons.

\subsection{Correctness of block composition}
Consider an ordered partition $0=t_0<t_1<\cdots<t_m=T$. Assume the resolver supplies exactly the factors in every block, the incoming state is transferred unchanged, and each accepted block correctly applies $F$. The base state is $\widehat S_0=I_d=M_0$. If $\widehat S_{\ell-1}=M_{t_{\ell-1}}$, then
\begin{equation}
\widehat S_\ell
=F_{t_{\ell-1}+1:t_\ell}(M_{t_{\ell-1}})
=M_{t_{\ell-1}}A_{t_{\ell-1}+1}\cdots A_{t_\ell}
=M_{t_\ell}\pmod{97}.
\label{eq:composition-proof}
\end{equation}
Induction yields $\widehat S_m=M_T$. The same argument applies recursively to a block partitioned into contiguous children: the final child's state is the parent block's result. Deterministic composition preserves correct execution under the stated coverage and arithmetic assumptions.

\subsection{Accepted-answer probability bound}
Let $C_\ell$ denote correctness of accepted block $\ell$, and let $C_{<\ell}=\bigcap_{j<\ell}C_j$. Assume $\Pr(E_0)\geq1-\eta$ and $\Pr(C_\ell\mid E_0,C_{<\ell})\geq1-\epsilon_\ell$ whenever the conditioning event has positive probability. A bound holding uniformly over the histories induced by adaptive selection implies the stated conditional bound. When every prefix conditioning event has positive probability, the chain rule gives
\begin{equation}
\Pr\left(E_0\cap\bigcap_{\ell=1}^{m}C_\ell\right)
=\Pr(E_0)\prod_{\ell=1}^{m}\Pr(C_\ell\mid E_0,C_{<\ell})
\geq(1-\eta)\prod_{\ell=1}^{m}(1-\epsilon_\ell).
\label{eq:chain-proof}
\end{equation}
If a prefix event has probability zero, the inequality follows by considering the first zero-probability prefix; the corresponding lower bound is zero. Correct structure and correct blocks imply the correct final answer by Equation~\ref{eq:composition-proof}. The elementary inequality $\prod_\ell(1-\epsilon_\ell)\geq1-\sum_\ell\epsilon_\ell$, together with nonnegativity, establishes Proposition~\ref{prop:reliability}. For a random number of blocks bounded by $m$, append error-free empty blocks to the accepted path. Raw sample error rates can be substituted only after establishing their relationship to errors in the selected answers.

\subsection{Cost, scaling, and the final partial block}
Write $T=qg+r$ with integers $q\geq0$ and $0\leq r<g$. A fixed-granularity execution has $q$ full blocks and one block of length $r$ when $r>0$. With $e(u,d)=a(d)u+b(d)$, summing actual block lengths gives $\sum_\ell e(g_\ell,d)=a(d)T+b(d)\lceil T/g\rceil$. Substitution into Equation~\ref{eq:cost} proves Equation~\ref{eq:affine-cost}. Charging every block as a full block instead overcounts the final block by $a(d)(g-r)$ when $r>0$.

For fixed $g,d$ and coefficients, the accepted-path cost is $\Theta(T)$. If a reference costs $a_0T$ and a candidate model costs $C_0+a_1T$, their costs are equal at $T=C_0/(a_0-a_1)$ when $a_0>a_1$; the candidate is cheaper above the crossing. The comparison assumes the stated cost models and requires a separate accuracy comparison. For positive $C_0,a$, the local log-log slope is
\begin{equation}
\frac{\mathrm d\log(C_0+aT)}{\mathrm d\log T}=\frac{aT}{C_0+aT}<1.
\label{eq:slope}
\end{equation}
A slope below one over a finite range can therefore arise from amortizing setup cost even when total work grows linearly. Source indices also require $O(\log T)$ bits, and rereading a full source at multiple decomposition levels can add horizon-dependent overhead. Any asymptotic model must include those costs.

\subsection{A conditional construction for reliable scaling}
Fix block-size bound $g$ and matrix dimension $d$, and put $m=\lceil T/g\rceil$. Suppose a complete acceptance procedure has error at most $A\exp(-\gamma K)$ per block, uniformly over relevant histories after selection, where $A,\gamma>0$. Suppose also the structural and completion error remains at most $\eta<\delta$. Choosing
\begin{equation}
K\geq\max\left\{1,\left\lceil\frac{1}{\gamma}\log\frac{Am}{\delta-\eta}\right\rceil\right\}
\label{eq:sample-scaling}
\end{equation}
ensures $mA\exp(-\gamma K)\leq\delta-\eta$, so Equation~\ref{eq:design} gives final-answer accuracy at least $1-\delta$. Since $m=\Theta(T)$ for fixed $g$, the required sample count is $O(\log(T+1))$. If total work attributable to each block is $O(K)$ and all remaining search work is $O(mK)$, the construction costs $O(T\log(T+1))$. With a dense $O(K^2)$ confidence computation per block, the corresponding computational bound becomes $O(T\log^2(T+1))$ under the same bounded-cost assumptions. Token charges and local computation should be accounted for in their respective resource units.

The exponential error law is an assumption about the complete acceptance procedure. Establishing the law requires a calibrated error model or an additional proof for a specified sampler and selector. {\concord}'s current confidence scores, repeated visits, and supplied one-rollout matrix runs establish neither the exponential law nor a convergence rate for accepted-answer correctness. The construction identifies a concrete route to scalable execution and the evidence required to support it.

\end{document}